\pdfoutput=1
\documentclass[11pt]{article}
\usepackage[preprint]{acl}
\usepackage{xurl}
\usepackage{times}
\usepackage{latexsym}
\usepackage[T1]{fontenc}
\usepackage[utf8]{inputenc}
\usepackage{microtype}
\usepackage{booktabs}
\usepackage{enumitem}
\setlist[itemize]{leftmargin=*,itemsep=0pt,parsep=0pt,topsep=3pt}
\setlist[enumerate]{leftmargin=*,itemsep=0pt,parsep=0pt,topsep=3pt}
\makeatletter
\renewcommand\paragraph{\@startsection{paragraph}{4}{\z@}{1.5ex plus 0.5ex minus .2ex}{-0.35em}{\normalsize\bfseries}}
\makeatother
\hypersetup{pdftitle={From Hosted Models to Open-Weight Judges: GauntletScore Sovereign Reaches 79.55 on LLM-AggreFact},pdfauthor={Ernie Hobbs, Jim Hinson}}

\title{From Hosted Models to Open-Weight Judges: GauntletScore Sovereign Reaches 79.55 on LLM-AggreFact}

\author{Ernie Hobbs \quad Jim Hinson \\
  Genstrata Inc., Winston-Salem, NC \\
  Correspondence: \texttt{ernie.hobbs@genstrata.com}}

\begin{document}
\maketitle

\begin{abstract}
GauntletScore Sovereign 1.0 scored 79.55 balanced accuracy on the full LLM-AggreFact test split (29,320 claims across 11 datasets), the same claims on which its hosted predecessor scored 79.51. Sovereign runs entirely on open-weight models from two U.S. developers, served on one GPU, for organizations that cannot send documents to an outside model service. Its three judges do not all come from the same developer and differ in their task training, and a fixed rule with no fitted weights combines their answers. The build was locked before the first test claim, and the benchmark ran once. The paired difference from the hosted version is +0.04 points (95\% document-bootstrap interval \textminus{}0.76 to +0.83), which is not distinguishable from zero. Under the run's original rule for claims cut off by time limits, the score would have been 79.54. Averaged over the 11 datasets, Sovereign approved fewer unsupported claims (20.61\% against 22.83\%) and kept fewer supported ones (79.72\% against 81.86\%). Across all 29,320 claims, it approved 224 fewer unsupported claims and kept 119 more supported ones, and its false-support rate was lower on 8 of the 11 datasets. Every claim received a supported or not-supported verdict from the engine. The highest average listed on the benchmark's leaderboard on 28 November 2026 was 79.5. We release per-claim verdicts and the scripts that reproduce the score and the comparison. The task adapters, the engine and the training data are proprietary and are not released.
\end{abstract}

\section{Introduction}\label{sec:1}

GauntletScore Sovereign 1.0 scored 79.55 balanced accuracy in a single locked run on the full LLM-AggreFact test split. Sovereign is a fact-checker that runs only on open-weight models that we serve ourselves. Our earlier version sent documents and questions to commercial models at outside providers \citep{hobbs2026}, and it scored 79.51 on the same claims. The paired difference, +0.04 points (95\% interval \textminus{}0.76 to +0.83), is not distinguishable from zero.

Pharmaceutical, biotech and medical-device companies often work with documents that they cannot send to an outside service, and sometimes they cannot send the questions either. Teams with that constraint need a checker that runs on hardware they control, with models they can inspect and keep at a fixed version. This study asks whether open-weight models small enough for one GPU can judge whether a document supports a claim as well as our hosted engine does.

MiniCheck showed that a small model trained on task examples can be a strong judge of document support \citep{tang2024a}. When judges are combined, those that share a base model or the same training examples may make the same errors, which limits what a second judge can add.

Sovereign's panel is designed to limit that overlap (Section~\ref{sec:3}). All three judges read every claim and each sentence of most multi-sentence claims, and a fixed rule combines their answers. We evaluated the complete system and did not measure error independence on the locked test.

Our contributions:

\begin{enumerate}
\item A panel of three open-weight judges combined by a fixed rule with no fitted weights (Section~\ref{sec:3}; patent pending).
\item All inference served on one GPU from a locked build, with no outside model call in the measured run (Section~\ref{sec:3}).
\item A single locked run with a paired comparison against the hosted-model engine on all 29,320 test claims, with a verdict on every claim (Sections~\ref{sec:5} and~\ref{sec:6}).
\item Per-claim verdicts and the scripts that reproduce the score and the paired comparison (Section~\ref{sec:8}).
\end{enumerate}

This report describes the design in outline only. We do not name the base models or disclose the training data, the prompts or the decision thresholds. Further detail is available to customers and to independent evaluators under a confidentiality agreement. The released verdicts support independent rescoring (Section~\ref{sec:8}), and Section~\ref{sec:7} lists what a reader cannot check.

\section{Background and related work}\label{sec:2}

We changed the models and the decision rule of our existing engine and compared the two systems on the same benchmark and the same claims.

\paragraph{Benchmark:} LLM-AggreFact \citep{tang2024a} collects human-labeled (document, claim, label) sets from 11 datasets: AggreFact-CNN and AggreFact-XSum \citep{tang2023}, TofuEval MediaSum and MeetingBank \citep{tang2024b}, WiCE \citep{kamoi2023}, REVEAL \citep{jacovi2024}, ClaimVerify \citep{liu2023a}, FactCheck-GPT \citep{wang2024}, ExpertQA \citep{malaviya2024}, LFQA \citep{chen2024} and RAGTruth \citep{niu2024}. The leaderboard scores balanced accuracy on each dataset and takes the unweighted mean of the 11. The full test split has 29,320 claims.

\paragraph{Our hosted-model engine:} The hosted-model GauntletScore (engine phase1.66) broke a claim into sentence-level rows and put typed questions to readers from three providers. Each answer was recorded in an evidence ledger and combined with a fixed Bayesian rule that counted a contradiction only when two readers agreed \citep{hobbs2026}. Readers A and B were commercial decision models, and Reader C was a general-purpose frontier model. On the full test split it scored 79.51 overall and 76.45 on AggreFact-CNN. Its stored verdicts are the baseline for every comparison in this report.

\paragraph{Fine-tuned checkers:} MiniCheck \citep{tang2024a} showed that a small model trained on synthetic examples could match GPT-4 on this benchmark. Bespoke-MiniCheck-7B \citep{bespoke2024}, Granite Guardian \citep{padhi2025} and FactCG \citep{lei2025} are later checkers of the same kind. In the configurations reported on this benchmark, each is a single fine-tuned checker that returns one verdict per claim, whereas Sovereign combines three judges.

\paragraph{Panels of judges:} Earlier work uses language models as judges \citep{zheng2023,liu2023b}, panels of language-model judges \citep{verga2024} and debate between models \citep{du2024}, and an older line of work combines noisy labelers \citep{dawid1979}. RAIM \citep{onofri2026} combines ten open-weight judges through a stacked logistic regression fitted on their outputs. Sovereign's panel has three judges and a fixed rule with no fitted weights. We evaluated it by a paired comparison on every test claim against the stored verdicts of an existing hosted system.

\paragraph{Comparing checkers:} We report each system's rates of approving unsupported claims and keeping supported ones beside the score, as dataset means and as pooled counts (Section~\ref{sec:6}). Checkers with similar balanced accuracy can make quite different errors and lead to different conclusions \citep{godbole2025}.

\section{System: GauntletScore Sovereign 1.0}\label{sec:3}

Sovereign replaces every hosted model with an open-weight model that we serve ourselves, and it uses a different fixed rule to turn the models' reads into a verdict. It keeps the hosted engine's evidence ledger. Because both the models and the rule changed, Section~\ref{sec:6} compares two complete systems.

Three judges read each claim against its whole document. They do not all come from the same developer, and they differ in their task training. The base models come from two U.S. developers and are publicly available, and we do not name them in this report. A fixed rule with no fitted weights combines the three reads. The judges also evaluate the individual sentences of most multi-sentence claims.

In the measured run, every model ran on one GPU (a 96 GB NVIDIA GH200), and the engine made no call to an outside model service. The benchmark supplied both the claims and the documents, so this evaluation did not cover searching for outside sources or extracting claims from a draft. Before a measured run, the runner compares the models, adapters and settings it serves with a recorded lock and refuses to start if they do not match. The date shown to every model is held fixed for the whole run.

\section{Training and development}\label{sec:4}

No training example came from the benchmark. We trained the task adapters on examples that we built for the system, each consisting of a claim, a passage or document, and a label. Before training, we screened every example against LLM-AggreFact's development and test splits and against the public source collections behind 10 of its 11 datasets, and we removed any example that shared a run of words with them. The eleventh dataset, REVEAL, has a gated source collection, so its claims were covered only through the two splits. The screen checked exact overlap with the material we trained on. It could not rule out paraphrases or text the base models saw in their own pretraining.

We selected the models and the decision rule's thresholds on LLM-AggreFact's development split, which included fresh development claims held back from earlier decisions. Serving settings were fixed by what the hardware allowed. We tuned nothing on the test split. We had used that split before, to score the hosted engine earlier in November 2026. That study examined 105 sampled test claims in an error analysis, and we knew its findings while we built Sovereign. The benchmark's own splits overlap as well. Of the 8,331 test documents, 220 appear verbatim in the development split, and they carry 387 test claims (1.3\%).

During Sovereign's development, no person read a test claim. Programs did read the test split, for overlap screening, scorer verification and prompt-length checks. The overlap screen hashed its text so that matching training examples could be removed. The scoring script was checked against the hosted engine's stored test verdicts and reproduced their score of 79.5136 exactly. Prompt lengths were counted to confirm that every prompt fit the serving window. Other scripts read test identifiers or cost fields, or read whole data files and kept only development claims. In our retained records, we found no evidence that an individual test outcome was used to choose a model, a rule, a threshold or a setting.

\section{The locked test}\label{sec:5}

The full test split ran once. The models, adapters and decision rule were locked before the first test claim and stayed fixed through the finish pass described below.

\paragraph{Pre-specified plan:} Before the first test claim, we waived an earlier development-score condition for starting the run and committed the measurement plan, the build identifiers and the scoring procedure. We also committed the wording of the outcome. The report would say whether the score beat the hosted engine's 79.5136, then give the paired difference with its interval, and it would call the two systems not distinguishable if that interval included zero. The runner checked the served build against the lock before its first call and would not start on a mismatch. In a development rehearsal of the locked build, 8 of 8,491 live verdicts differed from stored verdicts for the same build that we had assembled by replaying stored reads.

\paragraph{Run:} The test ran on one GH200 on 28 November 2026. It started at 8:51 a.m. Eastern time, and the first test claim was sent at 9:00 a.m. after the lock check. The main pass ended at 5:04 p.m. after 8.22 GPU-hours. The runner restarted 23 times after model-call timeouts and retried each interrupted check from the start.

\paragraph{Amendment:} The original plan counted a claim as not supported if time limits cut off its check repeatedly and left no finished check. After 2,825 claims, one claim had reached the retry limit without a finished check. We amended the completion rule before any interim or final Sovereign test score had been computed. Under the amended rule, every claim left without a finished check went to a finish pass on the same locked build, with longer time limits and more retries, and verdicts that were already finished were kept. Six claims met this condition, five in RAGTruth and one in TofuEval-MeetingBank. All six received a verdict in a finish pass that took 0.19 GPU-hours. Under the original rule, the score would have been 79.5432 instead of 79.5521. We report both, and both are above the hosted engine's 79.5136.

\paragraph{Interim scores:} The plan required the run to continue to the end whatever the interim scores showed. Progress reports carried an interim score from 10,710 claims onward, and the first was computed at 12:01 p.m., about two hours after the amendment was committed. During the run, we updated the file-copy and reporting scripts on a separate machine and extended the scoring script to apply the amendment. The locked build and the runner on the GPU machine stayed fixed.

\paragraph{File verification:} After the run, we pulled every result file from the GPU machine and compared it with its source by sha256. All 58,638 files from the main run and all 16 from the finish pass were identical to their sources.

\paragraph{Scoring:} The score is the leaderboard's balanced accuracy on each dataset, averaged over the 11 without weights. The comparison with the hosted engine is paired on the same claims. We resampled documents within each dataset (20,000 bootstrap replicates over 8,331 documents), because claims that share a document are not independent, whereas our earlier report resampled claims. Resampling documents gives a wider interval for the hosted engine's 79.51, 78.08 to 80.74 against 78.47 to 80.53. The intervals reflect uncertainty from sampling documents within these datasets. They do not capture variation from run to run or across hardware.

\section{Results}\label{sec:6}

Sovereign's 79.5521 beat the hosted engine's 79.5136 by 0.0385 points (Table~\ref{tab:headline}). The paired difference, Sovereign minus the hosted engine on the same claims, has a 95\% interval of \textminus{}0.76 to +0.83, so the two are not distinguishable.

\begin{table*}[t]
\centering\small
\begin{tabular}{lrr}
\toprule
 & Sovereign 1.0 & \begin{tabular}[b]{@{}r@{}}Hosted-model\\GauntletScore\end{tabular} \\
\midrule
Balanced accuracy, mean of the 11 datasets (official) & 79.55 & 79.51 \\
Under the run's original completion rule & 79.54 & Not applicable \\
95\% interval (document bootstrap) & 78.02 to 80.84 & 78.08 to 80.74 \\
False-support rate (unsupported claims judged supported), mean of the 11 datasets & 20.61\% & 22.83\% \\
Supported recall (supported claims judged supported), mean of the 11 datasets & 79.72\% & 81.86\% \\
Unsupported claims judged supported, all claims pooled & 891 of 6,488 & 1,115 of 6,488 \\
Supported claims judged supported, all claims pooled & 18,873 of 22,832 & 18,754 of 22,832 \\
Claims with an engine verdict & 29,320 of 29,320 & 29,313 of 29,320 \\
External model services used for inference & None & Yes \\
\bottomrule
\end{tabular}
\caption{Headline results on the full test split, 29,320 claims.}
\label{tab:headline}
\end{table*}

The hosted application rejected 7 test claims at its input check before any model call (4 in ClaimVerify, 3 in LFQA), and its stored score counted them as not supported. Across every possible labeling of those 7 claims, the hosted score ranges from 79.49 to 79.53. Sovereign gave all 7 a verdict, and its 79.55 is above that range.

\paragraph{Error rates:} Averaged over the 11 datasets, as the leaderboard weighs them, Sovereign approved fewer unsupported claims than the hosted engine (20.61\% against 22.83\%) and kept fewer supported ones (79.72\% against 81.86\%). Across all 29,320 claims, it approved 224 fewer unsupported claims (891 against 1,115 of 6,488) and kept 119 more supported ones (18,873 against 18,754 of 22,832). The supported-claim comparison reverses because RAGTruth holds 15,102 of the 22,832 supported claims and Sovereign kept more of them there (88.6\% against 84.9\%), while the leaderboard gives every dataset equal weight. By dataset, Sovereign's false-support rate was lower on 8 of the 11 and its supported recall was higher on 5 (Appendix~\ref{app:a}).

\begin{table*}[t]
\centering\small
\begin{tabular}{lrrrrr}
\toprule
Dataset & Claims & Sovereign 1.0 & Hosted & Difference & Pointwise 95\% interval of the difference \\
\midrule
AggreFact-CNN & 558 & 75.10 & 76.45 & \textminus{}1.35 & \textminus{}5.74 to +2.84 \\
AggreFact-XSum & 558 & 76.06 & 74.95 & +1.11 & \textminus{}1.97 to +4.21 \\
ClaimVerify & 1,088 & 80.04 & 77.52 & +2.52 & +0.49 to +4.57 \\
ExpertQA & 3,702 & 59.62 & 59.98 & \textminus{}0.36 & \textminus{}1.81 to +1.12 \\
FactCheck-GPT & 1,566 & 76.42 & 80.89 & \textminus{}4.47 & \textminus{}6.50 to \textminus{}2.54 \\
LFQA & 1,911 & 89.17 & 89.33 & \textminus{}0.16 & \textminus{}1.62 to +1.37 \\
RAGTruth & 16,371 & 87.90 & 87.84 & +0.06 & \textminus{}0.72 to +0.83 \\
REVEAL & 1,710 & 91.67 & 90.63 & +1.04 & \textminus{}0.35 to +2.36 \\
TofuEval-MediaSum & 726 & 74.73 & 74.74 & \textminus{}0.01 & \textminus{}3.40 to +2.68 \\
TofuEval-MeetingBank & 772 & 83.13 & 80.38 & +2.75 & +0.75 to +5.03 \\
WiCE & 358 & 81.24 & 81.94 & \textminus{}0.70 & \textminus{}5.28 to +3.87 \\
\midrule
\textbf{Mean of the 11} & \textbf{29,320} & \textbf{79.55} & \textbf{79.51} & \textbf{+0.04} & \textbf{\textminus{}0.76 to +0.83} \\
\bottomrule
\end{tabular}
\caption{Balanced accuracy by dataset, with Sovereign minus the hosted engine and the pointwise 95\% interval of that difference. Differences are between the displayed scores, as \texttt{compare.py} prints them; from unrounded scores, AggreFact-CNN is \textminus{}1.36 and TofuEval-MeetingBank is +2.74.}
\label{tab:bydataset}
\end{table*}

Table~\ref{tab:bydataset} gives balanced accuracy by dataset. Three of the 11 pointwise intervals exclude zero. Sovereign was ahead on TofuEval-MeetingBank (+2.75) and ClaimVerify (+2.52) and behind on FactCheck-GPT (\textminus{}4.47). After a post hoc Bonferroni adjustment for 11 comparisons (the 0.23rd and 99.77th percentiles of the same 20,000 replicates), only the FactCheck-GPT difference excludes zero (\textminus{}7.45 to \textminus{}1.70). The adjusted intervals for ClaimVerify (\textminus{}0.50 to +5.52) and TofuEval-MeetingBank (\textminus{}0.09 to +6.27) include zero. Supported recall on FactCheck-GPT was 59.3\% for Sovereign against 72.9\% for the hosted engine (Appendix~\ref{app:a}), and we have not examined the cause.

\paragraph{Disagreements:} The two systems decided 2,705 of the 29,320 claims differently, about 9\%. Sovereign was right on 1,524 of those and the hosted engine on 1,181. That margin is larger than the balanced score suggests because much of it is on RAGTruth, which holds more than half of the claims and counts as one of 11 dataset scores.

\paragraph{Leaderboard:} On 28 November 2026, the LLM-AggreFact leaderboard (\citeyear{leaderboard2026}) listed nimble-v4-max first with an average of 79.5 \citep{bespoke2026}. Its 11 published one-decimal scores average 79.45, so its unrounded average is below 79.505, under both GauntletScore scores. The leaderboard computes each average from the one-decimal scores it displays, and on that basis Sovereign would also show 79.5. We have no claim-level predictions for nimble-v4-max and cannot make a paired comparison. The hosted-model result was submitted to the maintainers on 16 November 2026. At the time of writing, neither GauntletScore version is listed.

\section{Discussion and limitations}\label{sec:7}

Sovereign's false-support rate was lower than the hosted engine's on 8 of the 11 datasets, and its supported recall was lower on 6 (Appendix~\ref{app:a}). On ClaimVerify and TofuEval-MeetingBank, Sovereign approved fewer unsupported claims and kept more supported ones. For ExpertQA, Sovereign approved 28.9\% of unsupported claims against 40.5\% and kept 48.1\% of supported claims against 60.5\%, for nearly the same balanced accuracy. FactCheck-GPT was its largest loss, where it approved 6.5\% against 11.1\% and kept 59.3\% against 72.9\%. Both supported recall and false approvals increased on RAGTruth, AggreFact-CNN and TofuEval-MediaSum. The test measured how often each kind of error occurs and did not measure what either kind costs in a review workflow.

The run took about 8.4 GPU-hours including the finish pass, an average of about 58 claims a minute on one GPU at the concurrency we used. We did not measure the time to check a single document.

\paragraph{Limitations:} We ran the test split once and did not estimate run-to-run variation on it. In the development rehearsal, 8 of 8,491 live verdicts differed from the stored replay. The test split had also been used before. The hosted engine was scored on it earlier in November 2026, which makes Sovereign our second system measured on it, and we knew those results, including the error analysis of 105 sampled test claims, during development. Our records show no test claim, label or per-claim verdict used to build or tune Sovereign (Section~\ref{sec:4}). This reuse weakens the test as evidence.

We evaluated only the complete system. We did not isolate the effects of individual judges, of the sentence-level decisions or of task training, and we did not measure error independence on the locked test.

LLM-AggreFact contains English-language documents and claims from news, encyclopedia pages, dialogue and web answers, and it supplies the claims to be checked. We built Sovereign for life-science documents and have not evaluated its accuracy on them. We have not evaluated extracting claims from a draft, and we plan a public benchmark built from clinical-trial reports. The labels on some datasets are uncertain, as in TofuEval's factual-consistency annotation, where expert annotators agreed with a Cohen's kappa of 0.42 on MediaSum and 0.34 on MeetingBank \citep{tang2024b}. Each of those two datasets also draws its test claims from only 15 source documents. With agreement that low and so few documents, we put little weight on differences on those two datasets.

The rule for claims cut off by time limits changed during the run, before the first Sovereign test score was computed (Section~\ref{sec:5}). The two rules give 79.5521 and 79.5432, which differ by 0.009 points. We measured one hardware configuration, a single 96 GB GH200. Other hardware can produce small numerical differences that change some verdicts, so a deployment on other hardware should first be checked against stored verdicts.

Readers with access to the gated benchmark labels can reproduce the scores from the released verdicts. They cannot regenerate the verdicts, because the base models are not named and the task adapters, the engine and the training data are not released. We would welcome an independent evaluation of the system.

\section{Release and reproducibility}\label{sec:8}

The Sovereign release is a Hugging Face dataset separate from the hosted engine's release, at \href{https://huggingface.co/datasets/Gauntletscore/gauntletscore-sovereign-1.0-llm-aggrefact}{\nolinkurl{huggingface.co/datasets/Gauntletscore/gauntletscore-sovereign-1.0-llm-aggrefact}}. It contains:

\begin{itemize}
\item Per-claim verdicts for all 29,320 test claims, in the same format and id scheme as the hosted engine's release.
\item \texttt{score.py}, which reproduces 79.5521 and Sovereign's per-dataset scores in Section~\ref{sec:6} from those verdicts and the official test split.
\item \texttt{compare.py}, which reproduces the hosted engine's scores and the paired comparison with the hosted engine's verdicts (20,000 replicates, seed 20261128), with the interval for each dataset and both systems' false-support rate and supported recall by dataset (Appendix~\ref{app:a}). It fetches those verdicts from their own release at a fixed revision.
\item \texttt{RUN\_RECORD.md}, the protocol of Section~\ref{sec:5}, including the amendment and the finish pass, with the sha256 of the other three files.
\end{itemize}

With these files and the gated benchmark labels, a reader can check the score and the comparison without running our system. The base models are publicly available, and we do not name them. The task adapters, training data, prompts and engine code are proprietary and are not released. We have preserved the exact build for audit as tagged commits for the engine, the runner and the finish pass, and as a dated, checksummed archive of every run file.

\section{Conclusion}\label{sec:9}

Sovereign 1.0 scored 79.55 on LLM-AggreFact in a single locked run, on one GPU and with no outside model call. The hosted-model engine scored 79.51 on the same claims, and the paired difference of +0.04 points (95\% interval \textminus{}0.76 to +0.83) is not distinguishable from zero. Sovereign's score is also above the highest average listed on the benchmark's leaderboard on 28 November 2026 (79.5), a comparison we could not pair. Averaged over datasets, Sovereign approved fewer unsupported claims and kept fewer supported ones than the hosted engine. Across all claims, it approved 224 fewer unsupported claims and kept 119 more supported ones. We plan to evaluate clinical-trial reports next.

\section*{Disclosures and acknowledgments}

\paragraph{Competing interests:} Both authors are founders and shareholders of Genstrata Inc., which sells GauntletScore.

\paragraph{Funding:} Genstrata Inc. funded this work.

\paragraph{Patents:} The system is patent pending.

\paragraph{Use of AI tools:} We used AI assistants to draft and edit text, write code and analysis scripts, and search the literature. The benchmark scores, intervals and counts in this report were produced by scripts from the run records and checked against them. We take full responsibility for the content.

\paragraph{Acknowledgments:} We thank the LLM-AggreFact maintainers and the authors of the eleven datasets.

\clearpage
\onecolumn
\appendix
\section{Supported recall and false-support rate by dataset}\label{app:a}

\begin{table}[h!]
\centering\small
\begin{tabular}{lrrrrrr}
\toprule
 & & & \multicolumn{2}{c}{Recall} & \multicolumn{2}{c}{False-support} \\
\cmidrule(lr){4-5}\cmidrule(lr){6-7}
Dataset & Supported claims & Unsupported claims & Sovereign & Hosted & Sovereign & Hosted \\
\midrule
AggreFact-CNN & 501 & 57 & 95.81 & 95.01 & 45.61 & 42.11 \\
AggreFact-XSum & 285 & 273 & 64.21 & 64.91 & 12.09 & 15.02 \\
ClaimVerify & 789 & 299 & 87.83 & 85.80 & 27.76 & 30.77 \\
ExpertQA & 2,971 & 731 & 48.10 & 60.45 & 28.86 & 40.49 \\
FactCheck-GPT & 376 & 1,190 & 59.31 & 72.87 & 6.47 & 11.09 \\
LFQA & 1,121 & 790 & 84.03 & 89.92 & 5.70 & 11.27 \\
RAGTruth & 15,102 & 1,269 & 88.57 & 84.90 & 12.77 & 9.22 \\
REVEAL & 400 & 1,310 & 92.50 & 96.00 & 9.16 & 14.73 \\
TofuEval-MediaSum & 554 & 172 & 94.22 & 91.34 & 44.77 & 41.86 \\
TofuEval-MeetingBank & 622 & 150 & 92.93 & 88.10 & 26.67 & 27.33 \\
WiCE & 111 & 247 & 69.37 & 71.17 & 6.88 & 7.29 \\
\midrule
\textbf{Mean of the 11} &  &  & \textbf{79.72} & \textbf{81.86} & \textbf{20.61} & \textbf{22.83} \\
\textbf{All claims pooled} & \textbf{22,832} & \textbf{6,488} & \textbf{82.66} & \textbf{82.14} & \textbf{13.73} & \textbf{17.19} \\
\bottomrule
\end{tabular}
\caption{Supported recall is the share of supported claims judged supported. False-support rate is the share of unsupported claims judged supported. Both are percentages. \texttt{compare.py} in the release prints the dataset rows and their means, and the pooled row is computed from the same verdicts and labels.}
\label{tab:rates}
\end{table}

\end{document}